# Executable guideline graphs improve large language model decision making in acute myeloid leukaemia

Shiyao Xie[1,2†], Ao Jiao[3†], Zhengli Xu[3†], Lijuan Hu[3], Anran Jia[3], Shuai Zhen[4], Chunxiao Guo[4], Qianrui Fan[4], Sangyu Li[3], Lihong Liu[3*], Jian Du[1,2*], and Xiangyu Zhao[3*]

[1]National Institute of Health Data Science, Peking University, Beijing, China.

[2]Institute of Medical Technology, Peking University Health Science Center, Beijing, China.

[3]Peking University People’s Hospital, Peking University Institute of Hematology, National Clinical Research Center for Hematologic Disease, Beijing Key Laboratory of Cell and Gene Therapy for Hematologic Malignancies, Peking University, Beijing, China.

[4]Ant Group Co. Ltd., Beijing, China.

[†]These authors contributed equally to this work.

[*]Address correspondence to: Xiangyu Zhao; zhao_xy@bjmu.edu.cn, Jian Du; dujian@bjmu.edu.cn, and Lihong Liu; liulihong@pkuph.edu.cn.

## ABSTRACT

**Objective:** To evaluate how large language models translate clinical knowledge into case-specific assessments and management recommendations, and whether executable guideline support improves this knowledge-to-action fidelity. **Materials and Methods:** We developed AMLbench, a 165-question guideline-grounded benchmark, and Guideline2Action, an executable guideline tool based on a schema that separates clinical findings, decision rules and actions. Seven large language models (LLMs) were studied under five generation or revision workflows, including retrieval-augmented generation (RAG) and two Guideline2Action-augmented conditions. Claim-level scoring separated knowledge, clinical assessment, management and safety. Stage-wise analyses compared model-derived and expert-annotated inputs, graph outputs and final responses. **Results:** Guideline2Action-augmented generation achieved 70.6% claim coverage versus 50.2% for unaugmented generation and 60.6% for retrieval-augmented generation across 106 reasoning cases. Guideline2Action-augmented verification reached 67.7% versus 50.5% with self-verification. Knowledge, assessment and management claims showed different coverage patterns. Management was consistently lowest (routine cases: 64.2%; complex cases: 38.9%). When Guideline2Action received expert-annotated inputs, 89.8% of reference claims were covered; model-derived inputs achieved 72.3% criterion-level consistency, and some reference-consistent graph outputs were omitted from final answers. **Discussion:** Separating knowledge, assessment and management claims revealed three connected demands in clinical reasoning. Executable guideline support increased coverage across all claim types. Stage-wise analysis revealed different failure modes at the patient-interpretation and tool-integration interfaces. **Conclusion:** Reliable translation from clinical knowledge to management recommendations requires attention to both tool execution and downstream use of its outputs. These benchmark findings warrant evaluation in independent clinical settings.

# INTRODUCTION

Clinical language models can reproduce substantial medical knowledge, yet an appropriate management recommendation requires more than factual recall. It requires interpretation of the patient's circumstances, evaluation of guideline conditions, and selection of actions with appropriate qualifications and timing. A response may therefore contain accurate clinical statements while omitting a necessary patient-specific determination or management step. We examine this knowledge-to-action problem as the connection between patient interpretation, conditional clinical reasoning and final recommendations, rather than treating medical knowledge and decision quality as interchangeable.

Acute myeloid leukaemia (AML) provides a demanding setting for investigating these requirements. Management depends on disease biology, treatment and relapse history, organ function, transplant eligibility and evolving complications.[1,2] Infection, treatment toxicity and events after haematopoietic stem-cell transplantation may impose competing or sequenced actions.[3,4] Previous evaluations have reported limitations in LLM-based clinical decision making,[5-7] and AML-focused studies have explored prognosis and treatment support.[8-10] However, an aggregate answer score can conceal whether a response covers the relevant clinical principles, correctly characterises the patient's state or specifies the management actions required by that state. We therefore developed AMLbench (Fig. 1A) to evaluate knowledge (K), assessment (A) and management (M) content separately within guideline-grounded questions.

External clinical tools can support different parts of this process. Evidence retrieval supplies relevant medical knowledge,[11-13] and tools used by clinical LLMs have also included bounded calculations and diagnostic information gathering.[14,15] Computer-interpretable guidelines offer a complementary approach by representing clinical recommendations as conditions that can be evaluated computationally.[16-20] In complex management decisions, however, the challenge is not only access to evidence or an individual calculation: patient findings must be connected to interacting prerequisites, exclusions and temporal constraints, and those determinations must be carried into the final recommendation. We developed Guideline2Action around an explicit decision-oriented graph schema (Fig. 1B) to support this conditional reasoning. Together, AMLbench and Guideline2Action enable systematic evaluation of knowledge-to-action translation: K/A/M claim scoring separates what models know from what they recommend, while stage-wise graph tracing reveals where executable reasoning succeeds and where final-answer integration fails.

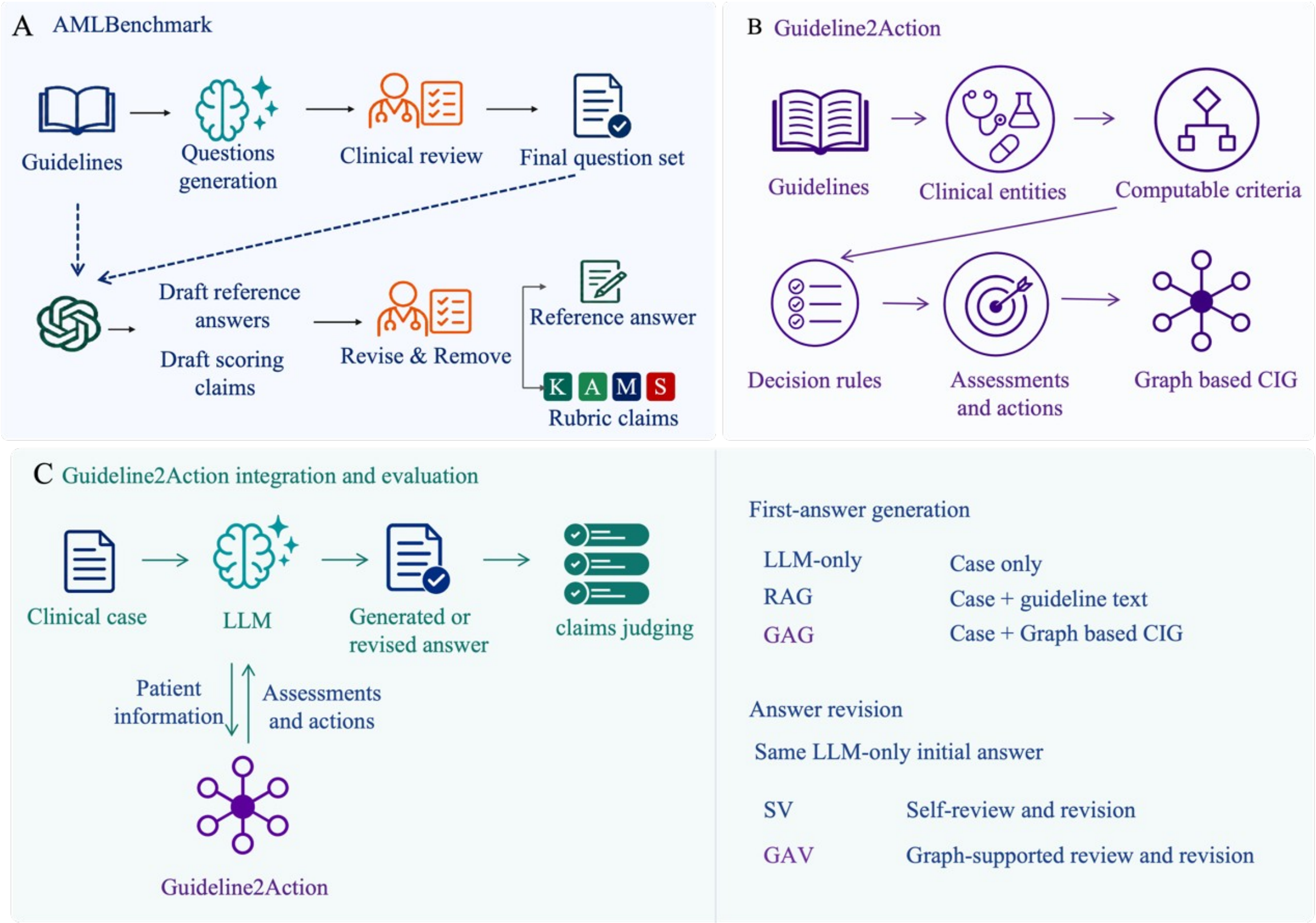

**Fig. 1.** Studying clinical knowledge-to-action translation with AMLbench and Guideline2Action. (A) Benchmark questions, reference answers and claims were generated with clinical expert review; claims separate knowledge (K), assessment (A), management (M), and safety (S). (B) Guideline concepts and conditional recommendations are represented in a computable graph. (C) LLMs supply patient information to Guideline2Action and incorporate its structured results into first answers or revisions. Comparison workflows comprise LLM-only, retrieval-augmented generation (RAG), Guideline2Action-augmented generation (GAG), self-verification (SV) and Guideline2Action-augmented verification (GAV).

We investigated knowledge-to-action translation in guideline-grounded AML decision support (Fig. 1C). We sought (1) to characterise knowledge, case assessment and management claim coverage across different levels of task complexity; (2) to compare workflows incorporating executable guideline outputs with unaugmented generation, retrieval-augmented generation and self-verification; and (3) to examine discrepancies at the patient-to-rule and rule-to-answer interfaces. Guideline recommendations relevant to each constructed case were predefined.

# MATERIALS AND METHODS

## Experimental and technical design

AMLbench, Guideline2Action and the comparison workflows were developed together as a three-part study design (Fig. 1). Materials comprised 35 clinical practice guidelines and expert consensus recommendations, from which 165 guideline-grounded questions of three task types were constructed and reviewed by a clinical panel (Fig. 2A). Retained questions carried prespecified reference answers and claim-level scoring criteria; the knowledge (K), assessment (A) and management (M) distinction applies to the 106 reasoning cases, and safety (S) claims recorded prespecified defects. The executable representation encoded the recommendations supporting each reasoning case as clinical entities, computable criteria, decision rules and linked actions, and was executed by a deterministic interpreter. Data collection comprised one model-generated response per model, question and workflow across the five workflows, together with Guideline2Action execution outputs at each graph interface. The analysis separated final-response K/A/M claim coverage from criterion-, rule- and action-level consistency of graph execution.

## Benchmark design for knowledge-to-action evaluation

AMLbench was developed from a reference library of 35 clinical practice guidelines and expert consensus recommendations covering AML diagnosis and classification, measurable residual disease, initial and relapsed or refractory treatment, haematopoietic stem-cell transplantation, and major treatment-related complications. The full guideline source list is provided in Supplementary Table S1.

Candidate questions were generated from this library using Gemini-3.1-Pro within three prespecified task types (Fig. 2A): knowledge questions (Q-K), routine-reasoning cases (Q-R1), and complex-reasoning cases (Q-R2). Q-K assessed guideline-grounded clinical knowledge. Q-R1 and Q-R2 were constructed clinical vignettes requiring application of multiple source recommendations. Q-R1 represented common clinical decisions, whereas Q-R2 required integration of interacting clinical factors, competing processes, or time-dependent actions. For each reasoning case, the set of recommendations used to construct that case was recorded and fixed as the case-grounding evidence set. Thus the experimental setting supplied case-relevant recommendations rather than asking models to select guidelines from an open corpus.

A review panel comprising two haematologists and one internist evaluated all candidate questions for relevance to AML, clinical relevance, consistency with clinical practice, factual accuracy, completeness of information, and redundancy. Items failing these criteria were excluded, whereas retained items were revised for clarity and clinical fidelity. After the question set was finalized, the clinical content and key decision points assessed by each retained item were annotated. For Q-R1 and Q-R2 cases, the fixed case-grounding evidence set was subsequently used as the common source for reference-answer construction and the guideline-supported evaluation conditions.

After question finalization, GPT-5 was used to draft reference answers and candidate scoring claims from the corresponding source recommendations. For Q-K questions, positive claims were designated as knowledge (K) claims by design. For Q-R1 and Q-R2 cases, positive claims were classified as knowledge (K), assessment (A), or management (M). K claims specified clinical principles and evidence-based considerations. A claims specified patient-specific determinations, including diagnosis, disease or complication status, severity, risk, and eligibility; assessments could remain unresolved when the available information was insufficient. M claims specified the clinical actions that follow, including investigation, treatment selection, initiation or withholding, modification, sequencing, and monitoring. For the reasoning cases, clinical experts reviewed the model-generated candidate claims against the underlying guideline evidence and revised, consolidated, removed, or added claims as needed before finalization.

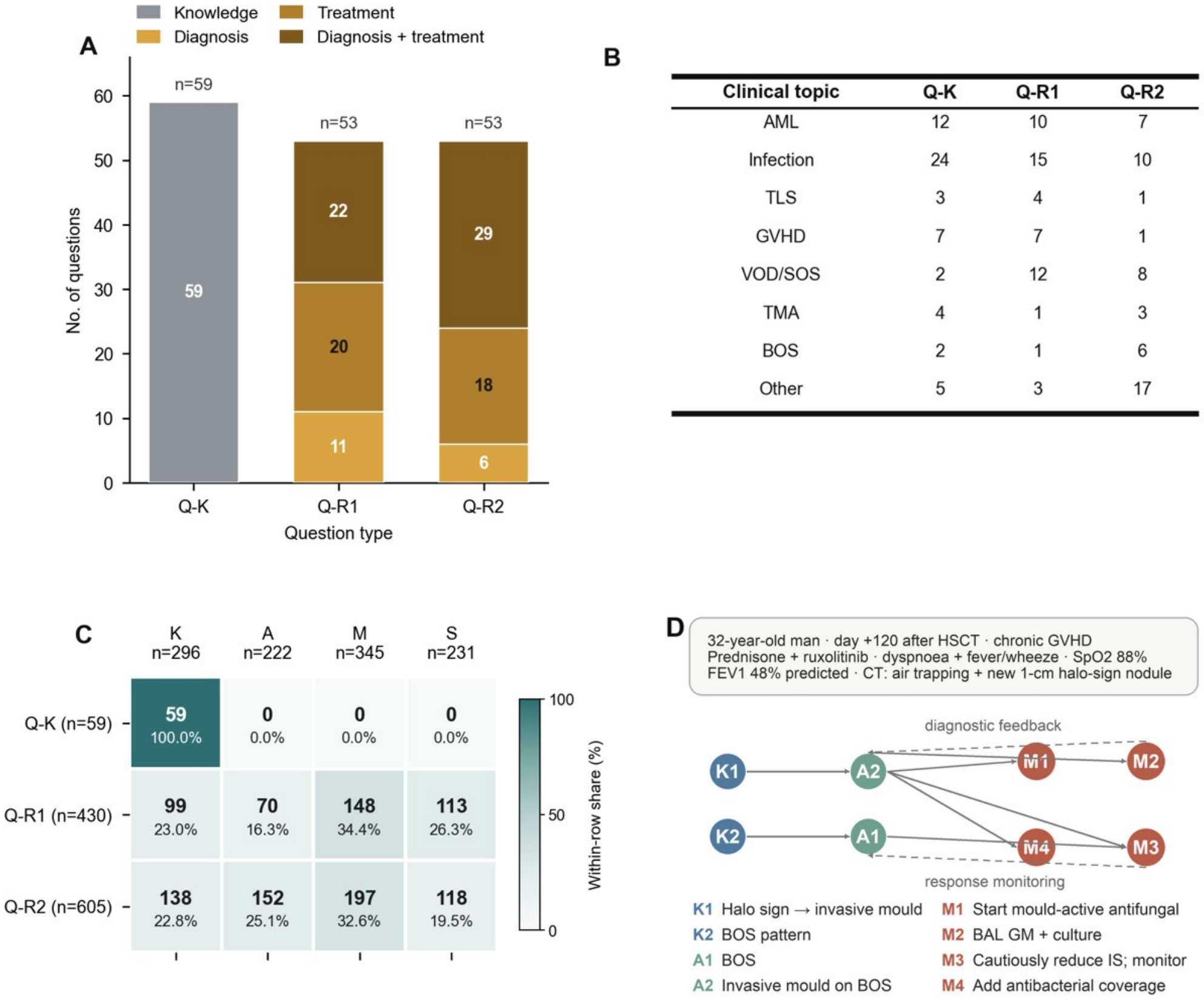

**B**

| Clinical topic | Q-K | Q-R1 | Q-R2 |
| --- | --- | --- | --- |
| AML | 12 | 10 | 7 |
| Infection | 24 | 15 | 10 |
| TLS | 3 | 4 | 1 |
| GVHD | 7 | 7 | 1 |
| VOD/SOS | 2 | 12 | 8 |
| TMA | 4 | 1 | 3 |
| BOS | 2 | 1 | 6 |
| Other | 5 | 3 | 17 |

**Fig. 2.** AMLbench separates knowledge, clinical assessment and management requirements. (A) Question types Q-K, Q-R1 and Q-R2. (B) AML-related topics by question type; topic counts are multi-label and do not sum to the number of questions. (C) Knowledge (K), assessment (A), management (M) and safety (S) claim counts and within-row proportions. (D) A case example links findings to different assessment and management requirements; dashed arrows indicate diagnostic feedback and response monitoring. AML=acute myeloid leukaemia. BOS=bronchiolitis obliterans syndrome. GVHD=graft-versus-host disease. HSCT=haematopoietic stem-cell transplantation. TA-TMA=transplantation-associated thrombotic microangiopathy. TLS=tumour lysis syndrome. VOD/SOS=veno-occlusive disease/sinusoidal obstruction syndrome.

## Guideline2Action: a graph schema for computable clinical decisions

Guideline2Action was built around a decision-oriented graph schema that specifies how conditional guideline recommendations are represented for patient-level evaluation (Fig. 3A). Its four linked components are clinical entities, computable clinical criteria, computable clinical decision rules and recommended clinical actions. Entities identify the concepts to which a recommendation refers, including symptoms or findings, diagnoses or conditions, laboratory and vital measurements, tests or procedures, and medications. Criteria specify how those concepts are assessed in an individual patient. The eight criterion categories in Fig. 3A comprise presence or absence, value thresholds, current status, count or frequency, time since an event, eligibility or safety, diagnostic criteria, and dose limits. A criterion identifies the patient variable needed for evaluation and, where applicable, a comparison operator, threshold or temporal window. This step converts a guideline prerequisite from a general clinical concept into an explicit, evaluable condition.

Decision-rule nodes reference defined criteria (schematically P1–P4 in Fig. 3A) and combine them using conjunction, disjunction, negation or minimum-count logic. They represent the conditions under which an assessment or management recommendation is supported, not supported or unresolved. Linked action nodes specify the resulting clinical operation or determination, such as initiating or continuing treatment, withholding or stopping treatment, dose adjustment, investigation, monitoring or assignment of clinical status; timing and sequencing qualifications are retained where encoded. Separating criteria, rule expressions and actions is a deliberate schema choice: patient-state inputs, conditional computations and recommended actions can be examined as discrete but connected elements. Guideline provenance is retained for the encoded components. A semi-automated, staged conversion process populated this schema by locating executable recommendations, extracting entities, conditions and actions, assembling rule expressions and linking them to actions. Structural validation checked field types, referenced elements and permitted operators or functions, with unresolved elements requiring correction or review. The recommendations predefined for each benchmark case determined the graph modules selected for execution.

The executable representations and the benchmark reference answers and scoring claims were developed independently and in parallel from the same underlying source recommendations. Both were finalized before any model run and were not adjusted to match one another.

For each selected graph module, the LLM supplied the patient variables needed for execution, drawing on information stated in or directly parsable from the vignette. It distinguished positive findings, explicit absence, unreported information and ambiguity, and provided supporting text when available; hypothetical interventions were not treated as completed events. Where a recommendation depended on clinical judgement rather than direct extraction, the model supplied a true, false or unknown judgement from the case evidence. These patient-state interpretations and judgements were model-dependent inputs, not determinations independently established by the rule interpreter.

The deterministic interpreter then evaluated the encoded criteria and rule combinations without further LLM involvement. Evaluations could return true, false or unknown, so missing or ambiguous case information did not automatically become a negative finding. The structured assessments and management actions returned by the interpreter retained encoded timing, sequencing and monitoring qualifications and were provided to the model without an intermediate LLM summarisation step. This architecture separates interpretation of patient information from execution of predefined conditional logic, while leaving final-answer integration to the LLM. Supplementary Appendix S2 provides an illustrative trace.

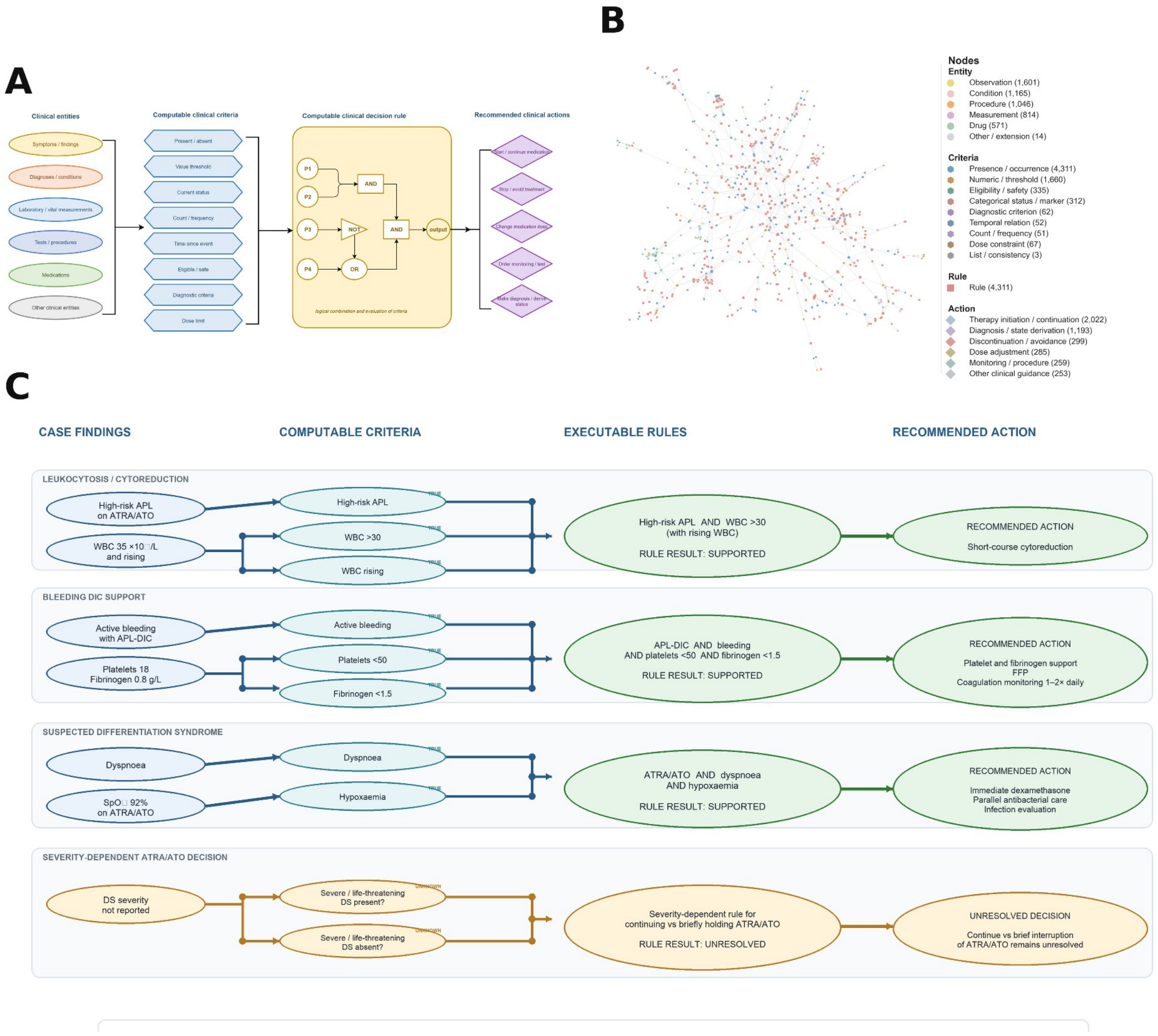

**Fig. 3.** Decision-oriented graph schema and case-level execution. (A) The Guideline2Action schema separates clinical entities and patient data, computable findings, decision rules and clinical actions. Conditions and actions remain linked to their source recommendations. (B) Representation of the guideline graph instantiated using this schema. (C) Example of an APL case in which observed findings support cytoreduction, bleeding support and treatment of suspected differentiation syndrome, while a severity-dependent ATRA-ATO decision remains unresolved. APL=acute promyelocytic leukaemia. ATO=arsenic trioxide. ATRA=all-trans retinoic acid. DIC=disseminated intravascular coagulation. DS=differentiation syndrome. $SpO_2$=peripheral oxygen saturation. WBC=white blood cell count.

## Models and comparison workflows

Seven language models were evaluated: Qwen3.6-27B, Qwen3.6-35B-A3B, DeepSeek-V4-Flash, DeepSeek-V4-Pro, DeepSeek-R1, Gemma-4-31B-IT, and Llama-3.3-70B-Instruct. One final answer per model, question, and workflow was included in the analysis. For each reasoning case, RAG and Guideline2Action drew on the same set of source recommendations underlying that case. This evidence-matched design compared different ways of using the same guideline basis and was not intended to evaluate guideline retrieval or generalization to previously unseen guideline sources.

Baseline evaluation included all 165 AMLbench questions, whereas the five-workflow comparisons and stage-wise analyses focused on the 106 reasoning cases (Q-R1 and Q-R2).

LLM-only generation served as the common reference: the model answered the clinical case without additional guideline evidence or Guideline2Action output.

Retrieval-augmented generation (RAG) supplied the fixed source recommendations underlying the case as guideline text. The model therefore had access to the relevant guideline text but remained responsible for determining how the recommendations applied to the patient.

Guideline2Action-augmented generation (GAG) supplied the patient-specific assessments and management actions produced by Guideline2Action from the corresponding model's extracted observations and specified clinical judgements during first-answer generation.

Self-verification (SV) began with the model’s LLM-only answer. The model first reviewed that answer for omissions, contradictions, unsafe or unsupported content, sequencing problems, and unclear or irrelevant material and then produced a revised answer without additional guideline evidence or tool output.

Guideline2Action-augmented verification (GAV) used the same review-and-revision structure as SV, but the review was informed by Guideline2Action. The revision step received the review suggestions together with a clinical handover generated directly from the Guideline2Action output, including supported actions, relevant qualifications, and unresolved conditions.

## Stage-wise analysis of knowledge-to-action fidelity

For the graph-augmented workflow, we analysed three successive interfaces: patient-information interpretation, conditional computation within the selected graph, and incorporation of structured results into the final answer (Fig. S1). The analysis therefore separates reference consistency of graph execution from final-answer claim coverage.

First, graphs were executed using expert-annotated case findings to assess the claim coverage achievable from the encoded guideline logic without model-derived patient inputs. Outputs were scored against finalized assessment and management (A/M) reference claims using the same claim-level criteria as final responses. This reference-input evaluation indicates how completely the encoded logic reaches the reference decision space when patient findings are supplied correctly.

Second, graph execution using model-derived patient inputs was compared with execution using expert-annotated inputs at criterion, rule and action levels, with the expert-input execution serving as the reference. Third, linked graph outputs were traced to gains and losses in A/M claims in GAG answers. This made it possible to distinguish discrepancies associated with the patient-to-rule interface from situations in which a reference-consistent graph result existed but was not preserved in the final answer.

Finally, final-response K/A/M hit rates were compared across models, workflows and case complexity. These analyses described where observed discrepancies occurred across the patient-to-rule and rule-to-answer interfaces.

## Outcomes and claim-level scoring

A judge model (GPT-5.6-Luna) evaluated generated answers and, where specified, Guideline2Action outputs against individual reference claims. For each judgement, the judge received only the question, the evaluated content and one reference claim. A positive claim was a hit only when the evaluated content explicitly and accurately satisfied its semantic requirement; absent, ambiguous, incorrect or contradictory content was a miss. K/A/M hit rates quantify how much prespecified reference content each answer covered. Safety-claim trigger rates denote the proportion of prespecified defects identified in evaluated answers. Clinical experts independently rescored 100 sampled claim-level judgements spanning models and workflows.

### Statistical analysis

Results are reported as descriptive proportions. Claim-level hit rates are the number of prespecified reference claims satisfied divided by the number of reference claims for the relevant model, workflow and question subset. Hit rates comparing unaugmented generation across models are presented with Wilson 95% confidence intervals (Fig. 4A). Consistency of graph execution was computed at criterion, rule and action levels, using expert-annotated-input execution as the reference. Safety-claim trigger rates are the proportion of prespecified defects identified among the answers evaluated. Agreement between the judge model and independent expert clinical rescoring was summarised as the proportion of agreement across 100 sampled claim-level judgements. Analyses were stratified by claim type (K, A, M and S), question type (Q-K, Q-R1 and Q-R2) and workflow.

## RESULTS

### AMLbench decomposes the clinical knowledge-to-action task

A total of 253 candidate questions were generated, comprising 118 Q-K, 69 Q-R1, and 66 Q-R2 items. Following clinical expert review, 59 Q-K, 53 Q-R1, and 53 Q-R2 questions were retained, yielding 165 AMLbench items. Of the 88 excluded items, 8 were not relevant to AML, 32 had limited clinical relevance, 6 were inconsistent with clinical practice, 11 contained factual errors, 27 lacked sufficient information, and 4 were redundant with other candidate items. Retained questions were subsequently revised and refined before finalization. Q-R1 cases represented common clinical situations requiring patient-specific interpretation, whereas Q-R2 cases combined multiple clinical factors, competing processes, or time-dependent conditional actions. Among the 106 reasoning cases, 17 focused on diagnosis, 38 on treatment, and 51 required both diagnostic interpretation and management (Fig. 2A). The eight main AML-related topics covered 140 questions (Fig. 2B). Infection was the most frequent topic.

For the 106 reasoning cases, GPT-5 initially generated 1,946 candidate scoring claims, comprising 1,057 positive and 889 negative claims. During clinical expert review, 458 (23.5%) were retained unchanged, 1,164 (59.8%) were modified, including consolidation of overlapping claims where appropriate, and 324 (16.6%) were removed. Experts additionally introduced 195 positive claims that were absent from the initial model-generated set. The final reasoning benchmark contained 237 knowledge (K), 222 assessment (A), 345 management (M) claims and 231 safety (S) claims (Fig. 2C).

These claim types mark different requirements within the same case (Fig. 2D). In a patient with chronic graft-versus-host disease (GVHD) and baseline obstructive lung disease who developed a new halo-sign pulmonary nodule, knowledge claims covered the need to consider invasive mould infection and to exclude infection before intensifying immunosuppression. Assessment claims specified the patient's state, distinguishing the pre-existing lung disease compatible with bronchiolitis obliterans syndrome (BOS) from a new suspected invasive mould infection without assuming a confirmed pathogen. Management claims specified the corresponding actions, including mould-active antifungal therapy, bronchoalveolar lavage (BAL)-based diagnostic testing, and adjustment rather than escalation of immunosuppression.

## Executable rules provide a computational interface for conditional action

The schema links clinical concepts and data to computable findings, executable rules and management actions (Fig. 3A). Computable findings represent case states such as presence or absence, numerical thresholds, temporal conditions, eligibility and diagnostic criteria. The rules determine whether an encoded action is supported, not supported or unresolved by the available information. The corresponding guideline graph (Fig. 3B) makes explicitly specified conditional computations executable and inspectable, rather than providing autonomous interpretation of the entire clinical record.

In an acute promyelocytic leukaemia (APL) case, the execution pathway returned a conditional action for each supported finding (Fig. 3C). High-risk disease with rising leukocytosis supported cytoreduction; active bleeding with thrombocytopenia and hypofibrinogenaemia supported management of disseminated intravascular coagulation; and dyspnoea with hypoxaemia supported treatment for suspected differentiation syndrome. The corresponding rules returned cytoreduction, platelet and fibrinogen support with coagulation monitoring, and immediate dexamethasone with concurrent infection-directed care. Differentiation-syndrome severity, however, was not established by the case, so the severity-dependent decision on continuation versus brief interruption of all-trans retinoic acid plus arsenic trioxide (ATRA-ATO) remained unresolved.

## Complex cases expose gaps between clinical assessment and management

We first examined unaugmented LLM responses across knowledge questions (Q-K), routine-reasoning cases (Q-R1) and complex-reasoning cases (Q-R2) (Fig. 4A). Q-K coverage reached 95% in DeepSeek-V4-Pro and varied widely across models. Coverage was higher on Q-K than on Q-R2 in all seven models, whereas the comparison with Q-R1 varied across models. Among reasoning cases, overall claim hit rates declined from Q-R1 to Q-R2 in every model. DeepSeek-V4-Pro had the highest Q-R1 hit rate (76.3%), whereas Qwen3.6-27B had the highest Q-R2 hit rate (51.3%). Coverage also varied across AML, infection, graft-versus-host disease (GVHD), veno-occlusive disease/sinusoidal obstruction syndrome (VOD/SOS), and bronchiolitis obliterans syndrome (BOS) scenarios (Fig. 4B).

The claim-domain comparison revealed a consistent difference between assessing a case and specifying its management: assessment claims had the highest hit rates and management claims the lowest across all seven models at both complexity levels (Fig. 4C–D). From Q-R1 to Q-R2, pooled hit rates declined by 22.9 percentage points for assessment, 28.3 for knowledge and 29.2 for management. Prespecified safety-claim triggers were generally more frequent in Q-R2 (Fig. 4C). Clinical experts agreed with the judge on 92% of 100 independently checked claim judgements. These results describe differences in coverage across claim types and complexity.

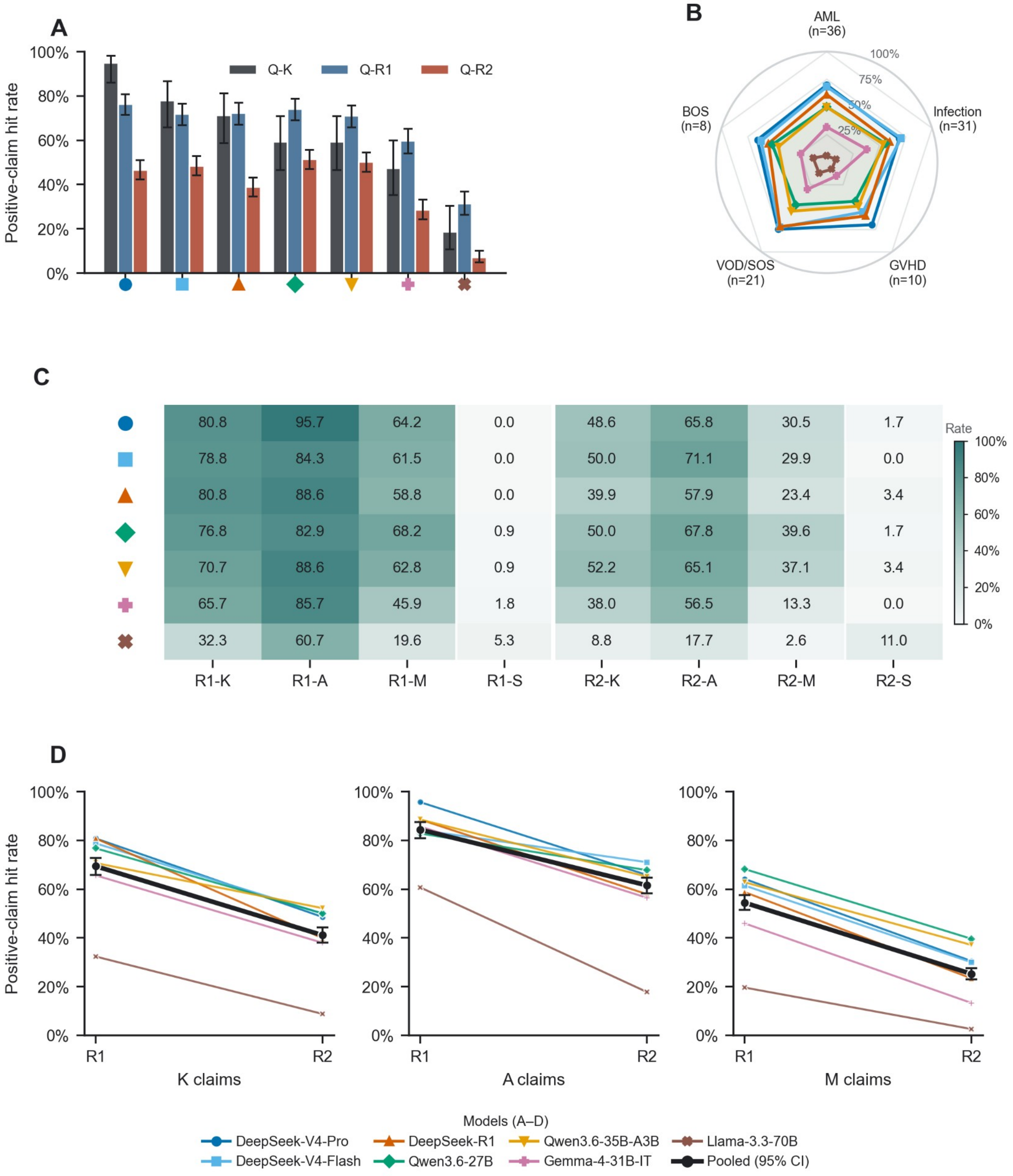

**Fig. 4.** Clinical knowledge, assessment and management claim coverage in unaugmented language models. (A) Positive-claim hit rates by question type and model, with Wilson 95% confidence intervals. (B) Hit rates across five clinical scenarios with Q-R1 and Q-R2 pooled. (C) K/A/M hit rates and safety-claim trigger rates in Q-R1 and Q-R2; lower S values indicate fewer prespecified defects. (D) Within-model change from routine to complex reasoning by claim domain; the black line shows pooled estimates.

## Tool-augmented workflows increase claim coverage across claim domains

Given the lower coverage of management content and the decline in complex cases under LLM-only generation, we next examined whether executable guideline support was associated with more complete final responses (Fig. 5A). Across the 106 reasoning cases, pooled positive-claim hit rates were 50.2% for LLM-only generation, 60.6% for retrieval-augmented generation (RAG) and 70.6% for Guideline2Action-augmented generation (GAG). RAG had higher first-answer hit rates than LLM-only in all seven models, while GAG was highest in five. Pooled final-answer coverage after self-verification remained close to that of LLM-only generation (50.5% versus 50.2%). Guideline2Action-augmented verification (GAV) exceeded SV in final claim hit rate for every model, with pooled values of 67.7% and 50.5%, respectively.

Higher coverage with Guideline2Action support extended to knowledge, assessment and management claims and to both Q-R1 and Q-R2 cases (Fig. 5B–C). Guideline2Action support increased management claim coverage. Management remained the most challenging claim domain in 34 of 35 model–workflow combinations, and Q-R2 scores remained below Q-R1 in every workflow, indicating systematic complexity-related demands. Within each complexity level, GAG exceeded LLM-only and GAV exceeded SV in every model. Prespecified safety-claim triggers occurred mainly in Llama-3.3-70B-Instruct and were less frequent with Guideline2Action support. Thus, Guideline2Action support raised coverage in every claim domain and at both complexity levels.

### Stage-wise tracing separates losses before and after graph execution

Under expert-annotated case findings, Guideline2Action outputs covered 89.8% (509/567) of finalized assessment and management reference claims, including 90.1% (200/222) of assessment claims and 89.6% (309/345) of management claims. This demonstrates that the encoded guideline logic captures the reference decision space. Model-derived inputs achieved 72.3% criterion-level consistency (Fig. 5D).

To examine why improved workflow-level coverage did not fully resolve these gaps, we compared graph executions based on model-derived patient inputs with executions based on expert-annotated inputs (Fig. 5D). Reference consistency was higher at the criterion level than at the rule and action levels in every model. Criterion-level consistency ranged from 68% to 82% across models, systematically exceeding final-answer A/M hit rates (52–71%). This systematic gap indicates that losses occur downstream of graph execution and upstream of the final response.

Claim–graph linkage provided a complementary view of the rule-to-answer interface (Fig. 5E). Many assessment and management claims recovered under GAG relative to LLM-only or RAG were linked to reference-consistent rule or action outputs. Yet some claims present in comparator answers were absent after GAG despite a reference-consistent linked graph result. Accordingly, a correct structured determination may support a recovered clinical recommendation but does not ensure that the LLM will preserve it. Fig. 5D and Fig. 5E therefore describe different limitations: disagreement associated with patient-derived graph inputs and incomplete incorporation of graph results into final responses.

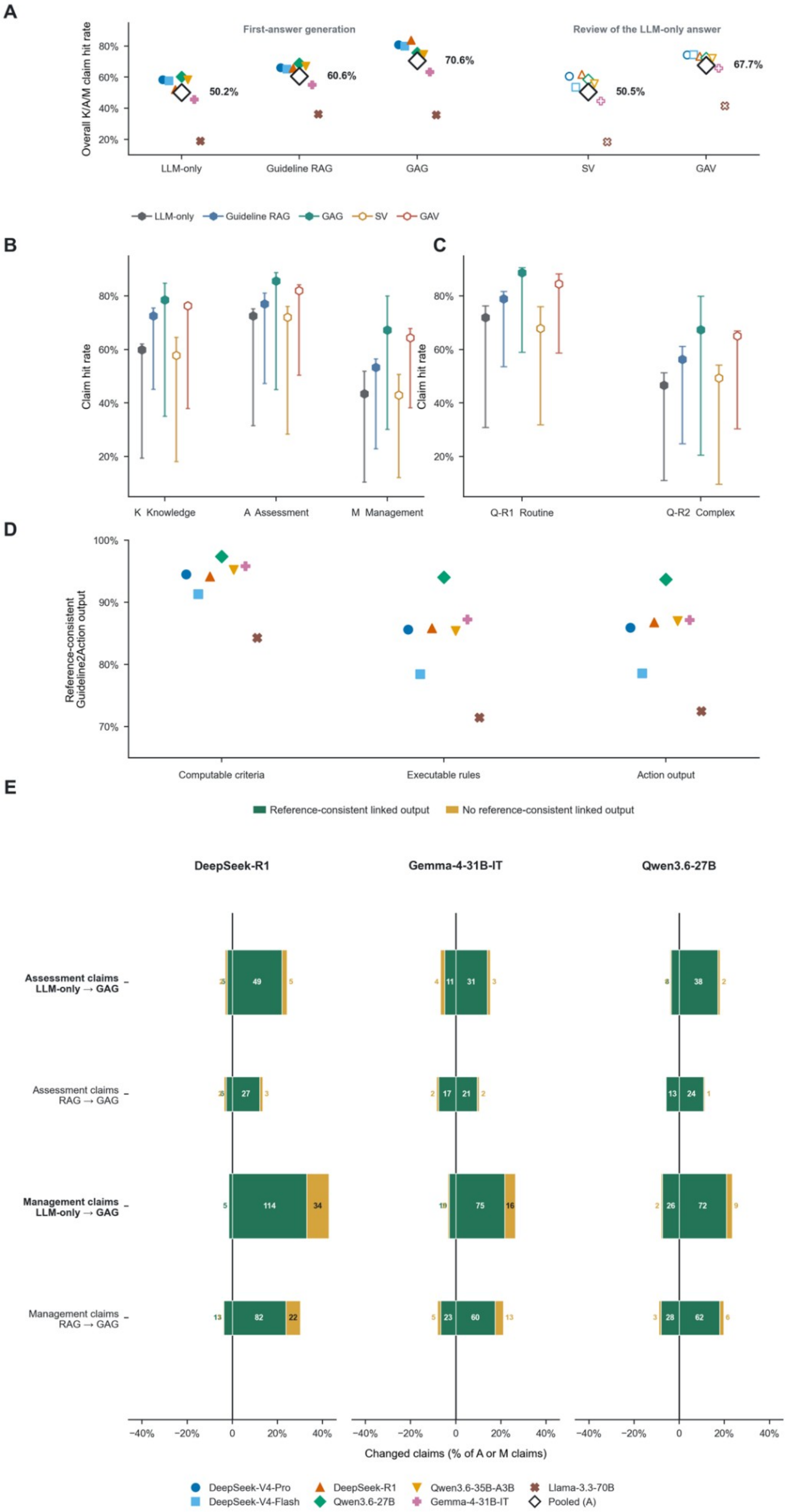

**Fig. 5.** Workflow comparisons and stage-wise reliability of guideline-supported LLM responses. Seven models were compared across five workflows. (A) Overall positive-claim hit rates; symbols show individual models and open diamonds pooled rates. (B) Knowledge (K), assessment (A) and management (M) hit rates; lines denote model range and hexagons the median. (C) Corresponding results in routine (Q-R1) and complex (Q-R2) reasoning cases. (D) Consistency of computable

criteria, rules and actions for graph execution using model-derived inputs, referenced to execution with expert-annotated inputs. (E) Linked gains and losses in final A/M claims under GAG in three representative models. Thick and thin bars compare GAG with LLM-only and RAG, respectively; gains extend right and losses left. Green denotes reference-consistent linked graph results, amber no fully reference-consistent linked result, and numbers indicate claim counts.

## DISCUSSION

The principal finding is that knowledge-to-action translation involves distinct, connected demands that are not captured by a single clinical answer score. In AMLbench, increasingly complex cases had lower reference-claim coverage, with management recommendations consistently less completely represented than patient-state assessments. This extends the difference between medical knowledge and clinical decision making observed in previous LLM evaluations.[5-7,21-24] K/A/M differences describe which types of reference content appeared in answers. Tracing individual recommendation losses requires the linked graph analysis presented in Fig. 5D–E.

The decision-oriented schema provides a way to make the clinical logic underlying such recommendations explicit. By separating clinical entities, patient-evaluable criteria, conditional decision rules and resulting actions, Guideline2Action assigns different responsibilities to the LLM and the deterministic interpreter. The model interprets clinical narrative and supplies patient findings or judgements; the interpreter evaluates the encoded conditions; the model then incorporates structured assessments and actions into the final response. Staged guideline conversion and structural checks make this schema constructible and internally checkable, rather than representing independent sources of clinical reasoning. The higher claim coverage in GAG and GAV is consistent with the usefulness of such support. These workflow comparisons demonstrate aggregate effects across multiple design components.[16-20,25]

The stage-wise results expose a limitation that overall workflow comparisons would miss. Model-derived inputs did not always reproduce expert-input criterion, rule and action results (Fig. 5D), and even reference-consistent graph outputs were sometimes omitted from the final recommendation (Fig. 5E). These are two different interfaces: accurate rule execution depends on the information and clinical judgements supplied to it, while a correct tool result must still be interpreted and expressed by the LLM. The finding is relevant to clinical LLM systems that use specialized tools, whether for calculation, information gathering or more complex decision support.[14,15] Evaluation of such systems should therefore report component outputs alongside final-answer coverage, keeping their denominators apart.

Guideline2Action output depends on the patient variables supplied to it: criterion-level consistency ranged from 68% to 82% across models, so the workflow differences reported here include the effect of each model's own interpretation of the case. The five workflows were compared as delivered designs, so the differences observed correspond to the whole delivery rather than to any single component. Each model–question–workflow combination contributed one response, and judge-model decisions were verified against 100 expert-scored claims.Transfer to prospective clinical use remains to be tested..[26]

## CONCLUSION

In this guideline-grounded AML benchmark, knowledge-to-action translation involved different demands in interpreting patient context, applying conditional decision logic and preserving tool-derived assessments in final recommendations. Executable guideline support increased claim coverage by 20.4 percentage points over unaugmented generation. Stage-wise analysis revealed discrepancies at both the patient-interpretation stage (72.3% criterion-level consistency with expert-annotated inputs) and the rule-to-answer integration stage. These findings support K/A/M separation and executable reasoning support as complementary approaches for evaluating clinical LLMs. Prospective validation in independent clinical settings should assess whether these benchmark observations translate to improved decision quality and patient safety.

## ETHICAL APPROVAL

Not applicable. AMLbench consists of guideline-grounded questions and constructed clinical vignettes.

## DATA AVAILABILITY

The complete AMLbench dataset, including benchmark questions and finalized scoring claims, is available from the corresponding authors upon reasonable request. Three illustrative benchmark examples are provided in Supplementary Appendix S1. The implementation of Guideline2Action is publicly available at https://github.com/Shiyaoa/guideline2action, and the claim-level evaluation and judge-model scoring pipeline is available at https://github.com/AQ-MedAI/MedicalAiBenchEval.

## FUNDING

This work was supported by the National Natural Science Foundation of China (72674017), the Beijing Municipal Science and Technology Plan, AI + Health Collaborative Innovation Cultivation Project (No. Z251100006025002), and the Beijing Outstanding Young Scientists Project (JWZQ20240101001). The funders had no role in study design, data collection, data analysis, data interpretation, manuscript preparation, or the decision to submit the manuscript for publication.

## AUTHORS’ CONTRIBUTIONS

Conceptualization: Shiyao Xie, Ao Jiao, Zhengli Xu. Investigation: Shiyao Xie, Ao Jiao. Formal analysis: Shiyao Xie, Ao Jiao, Zhengli Xu. Data curation: Zhengli Xu, Ao Jiao, Lijuan Hu, Shuai Zhen, Chunxiao Guo, Qianrui Fan. Validation: Zhengli Xu, Ao Jiao, Lijuan Hu, Anran Jia, Sangyu Li. Writing – original draft: Shiyao Xie, Ao Jiao. Writing – review & editing: Jian Du, Xiangyu Zhao. Supervision: Lihong Liu, Jian Du, Xiangyu Zhao. Funding acquisition: Jian Du, Xiangyu Zhao.

## CONFLICTS OF INTEREST

The authors declare no competing interests.

# ACKNOWLEDGMENTS

During preparation of this work, the authors used ChatGPT and Codex (OpenAI) for language editing, reference formatting, and journal-format checks. The authors reviewed and edited all output and take responsibility for the final manuscript.

# SUPPLEMENTARY MATERIALS

Supplementary material includes the guideline source list (Table S1), the stage-wise analytical framework (Fig. S1), illustrative benchmark questions (Appendix S1), and an execution trace (Appendix S2).

# REFERENCES

1. Short NJ, Rytting ME, Cortes JE. Acute myeloid leukaemia. The Lancet 2018;**392**(10147):593-606 doi: 10.1016/s0140-6736(18)31041-9.

2. Baden D, Wolgast N, Altrock PM, et al. Epidemiology, survival, and treatment of acute myeloid and lymphoblastic leukaemia in Germany: a nationwide population-based registry analysis. The Lancet Regional Health - Europe 2025;**59**:101503 doi: 10.1016/j.lanepe.2025.101503.

3. Zheng W, Wang S, Peng B, Gao X. A Population□Based Study of Infectious Diseases Mortality Risk in Patients With Hematologic Malignancies 2000–2020. Cancer Medicine 2025;**14**(7):e70850 doi: 10.1002/cam4.70850.

4. Sheng M, Ritchie B, Afshari Mirak S, Tirumani S, Ramaiya N. Review of Fusariosis in Patients with Hematologic Malignancies. Radiology: Imaging Cancer 2025;**7**(6):e250174 doi: 10.1148/rycan.250174.

5. Hager P, Jungmann F, Holland R, et al. Evaluation and mitigation of the limitations of large language models in clinical decision-making. Nature Medicine 2024;**30**(9):2613-22 doi: 10.1038/s41591-024-03097-1.

6. Qiu P, Wu C, Liu S, et al. Quantifying the reasoning abilities of LLMs on clinical cases. Nature Communications 2025;**16**(1):9799 doi: 10.1038/s41467-025-64769-1.

7. Zhou S, Xie W, Li J, et al. Automating expert-level medical reasoning evaluation of large language models. npj Digital Medicine 2026;**9**(1):34 doi: 10.1038/s41746-025-02208-7.

8. Lin X, Xu D, Zhuo N, et al. Benchmark evaluation of large language models in acute myeloid leukemia prognosis. Blood 2025;**146**(Supplement 1):7954-54 doi: 10.1182/blood-2025-7954.

9. Sanghvi A, Adhikari N, Chowdhry V, Sarkis T, Nanavaty D, Kwok YFR. Evaluating artificial intelligence (AI) as a clinical decision support tool for AML patients. Blood 2025;**146**(Supplement 1):6214-14 doi: 10.1182/blood-2025-6214.

10. Swoboda D, Wang J, Kehoe T, Rivero G, Nazha A. Artificial intelligence□driven virtual tumor board enhances precision care in Acute Myeloid Leukemia (AML). Blood 2025;**146**(Supplement 1):5176-76 doi: 10.1182/blood-2025-5176.

11. Kresevic S, Giuffrè M, Ajcevic M, Accardo A, Crocè LS, Shung DL. Optimization of hepatological clinical guidelines interpretation by large language models: a retrieval augmented generation-based framework. npj Digital Medicine 2024;**7**(1):102 doi: 10.1038/s41746-024-01091-y.

12. Hu Y, Xuan W, Zhou Q, et al. A self-correcting Agentic Graph RAG for clinical decision support in hepatology. Frontiers in Medicine 2025;**12**:1716327 doi: 10.3389/fmed.2025.1716327.

13. Wang L, Chen X, Deng X, et al. Prompt engineering in consistency and reliability with the evidence-based guideline for LLMs. npj Digital Medicine 2024;**7**(1):41 doi: 10.1038/s41746-024-01029-4.

14. Goodell AJ, Chu SN, Rouholiman D, Chu LF. Large language model agents can use tools to perform clinical calculations. npj Digital Medicine 2025;**8**(1):163 doi: 10.1038/s41746-025-01475-8.

15. Schmidgall S, Ziaei R, Harris C, et al. AgentClinic: a multimodal benchmark for tool-using clinical AI agents. npj Digital Medicine 2026;**9**(1):499 doi: 10.1038/s41746-026-02674-7.

16. Wang D, Peleg M, Tu SW, et al. Representation primitives, process models and patient data in computer-interpretable clinical practice guidelines. International Journal of Medical Informatics 2002;**68**(1-3):59-70 doi: 10.1016/s1386-5056(02)00065-5.

17. Shiffman RN, Michel G, Essaihi A, Thornquist E. Bridging the Guideline Implementation Gap: A Systematic, Document-Centered Approach to Guideline Implementation. Journal of the American Medical Informatics Association 2004;**11**(5):418-26 doi: 10.1197/jamia.m1444.

18. Peleg M. Computer-interpretable clinical guidelines: a methodological review. J Biomed Inform 2013;**46**(4):744-63 doi: 10.1016/j.jbi.2013.06.009 [published Online First: 2013/06/29].

19. Mehl G, Tunçalp Ö, Ratanaprayul N, et al. WHO SMART guidelines: optimising country-level use of guideline recommendations in the digital age. The Lancet Digital Health 2021;**3**(4):e213-e16 doi: 10.1016/s2589-7500(21)00038-8.

20. Deng R, Martin G, Wang T, et al. CPGPrompt: translating clinical guidelines into large language model-executable decision support. Journal of the American Medical Informatics Association 2026;**33**:855-62 doi: 10.1093/jamia/ocag026.

21. Sabile JMG, Zhang P, Parwani AV, Chobrutsiky B, Gandhi AP, Srisuwananukorn A. Toward Clinically Actionable Machine Learning and Artificial Intelligence Algorithms in Acute Leukemia: A Systematic Narrative Review. Acta Haematologica 2025;**148**(5):583-99 doi: 10.1159/000547532.

22. Levine DM, Tuwani R, Kompa B, et al. The diagnostic and triage accuracy of the GPT-3 artificial intelligence model: an observational study. The Lancet Digital Health 2024;**6**(8):e555-e61 doi: 10.1016/s2589-7500(24)00097-9.

23. de Hond A, Leeuwenberg T, Bartels R, et al. From text to treatment: the crucial role of validation for generative large language models in health care. The Lancet Digital Health 2024;**6**(7):e441-e43 doi: 10.1016/s2589-7500(24)00111-0.

24. Kim J, Podlasek A, Shidara K, Liu F, Alaa A, Bernardo D. Limitations of large language models in clinical problem-solving arising from inflexible reasoning. Scientific Reports 2025;**15**(1):39426 doi: 10.1038/s41598-025-22940-0.

25. Liu S, Peterson JF, Wright A. How Generative AI Should Transform Clinical Decision Support. JAMA 2026;**336**(7):543-46 doi: 10.1001/jama.2026.13187.

26. Freyer O, Wiest IC, Kather JN, Gilbert S. A future role for health applications of large language models depends on regulators enforcing safety standards. The Lancet Digital Health 2024;**6**(9):e662-e72 doi: 10.1016/s2589-7500(24)00124-9.